\pdfoutput=1
\documentclass[letterpaper]{article} 
\usepackage[preprint]{aaai2027}  
\usepackage[hyphens]{url}  
\usepackage{graphicx} 
\usepackage{natbib}  
\usepackage{caption} 
\usepackage{algorithm}
\usepackage{algorithmic}

\usepackage{booktabs}

\usepackage{multirow}
\usepackage{amsmath}
\usepackage{amssymb}
\usepackage[capitalize,noabbrev]{cleveref}
\usepackage{tabularx}
\usepackage{array}
\usepackage{placeins}

\newcommand{\trua}{\textsc{TRUA}}
\newcommand{\clutrr}{\textsc{CLUTRR}}
\newcommand{\softmax}{\operatorname{softmax}}
\newcommand{\CE}{\operatorname{CE}}

\newcommand{\MLP}{\operatorname{MLP}}
\newcolumntype{Y}{>{\raggedright\arraybackslash}X}
\newcolumntype{C}[1]{>{\centering\arraybackslash}p{#1}}

\title{Transition-Regularized Unit Attention: Goal-Conditioned Selection for Multi-Step Reasoning over Text}
\author{
    Yao Wang\textsuperscript{\rm 1,2,3,4},
    Katsumi Inoue\textsuperscript{\rm 5},
    Weiqun Wang\textsuperscript{\rm 1,2},
    Kun Gao\textsuperscript{\rm 3,4}\corresponding
}
\affiliations{
    \textsuperscript{\rm 1}University of Chinese Academy of Sciences, Beijing 100049, China\\
    \textsuperscript{\rm 2}Institute of Automation, Chinese Academy of Sciences, Beijing 100190, China\\
    \textsuperscript{\rm 3}Zhongguancun Academy, Beijing 100094, China\\
    \textsuperscript{\rm 4}Zhongguancun Institute of Artificial Intelligence, Beijing 100094, China\\
    \textsuperscript{\rm 5}National Institute of Informatics, Tokyo 101-8430, Japan\\
    wangyao2025@ia.ac.cn, inoue@nii.ac.jp, weiqun.wang@ia.ac.cn, kungao@pku.edu.cn
}

\begin{document}
\maketitle
\thispagestyle{plain}

\begin{abstract}
Beyond surface-level comprehension, reliable multi-step reasoning over text is central to advanced language understanding, as models must compose nonlocal evidence to derive conclusions. Yet models may exploit reasoning shortcuts, matching salient local patterns rather than selecting the entities, facts, rules, or propositions required by a query. Pretrained Transformer encoders preserve the natural-language interface, but content-based attention and final-label supervision leave intermediate unit selection weakly constrained. Graph and proof systems offer stronger control, yet they require structural inputs absent from standard text tasks. We propose Transition-Regularized Unit Attention (\trua{}), an end-to-end framework that models intermediate selection as a goal-conditioned transition distribution over text-grounded units, regularized by ordered reasoning paths or unordered evidence sets under one objective. We instantiate this framework with a two-branch unit-attention core separating inter-unit aggregation from query-guided step selection. Across entity-path and proposition-reasoning benchmarks, \trua{} improves length generalization, aligns selection with reference transitions or evidence, delivers gains that transfer across attention cores, and retrieves complete multi-premise support sets more often than matched content attention. These results are consistent with reduced reliance on reasoning shortcuts and offer a practical route toward evidence-grounded reasoning directly from text.
\end{abstract}

\section{Introduction}
\label{sec:intro}

Large language models show broad task generality via in-context learning \citep{brown2020language}, yet reliable multi-step reasoning over text remains a bottleneck across out-of-distribution deduction \citep{saparov2023language}, systematic logical patterns \citep{parmar2024logicbench}, compositional generalization \citep{dziri2023faith}, and multi-path inference \citep{khalid2025shallow}. Fluent answer prediction does not ensure that a model composes distributed facts, rules, or propositions whose consequences are not locally stated. We study \emph{multi-step reasoning over text}, where answering a query requires selecting and composing \emph{text-grounded reasoning units} (entities, facts, rules, or propositions) through intermediate inference steps. Unlike local classification, relevant units may be separated by distractors, intermediate conclusions may themselves serve as evidence, and which units matter changes with the query.
\begin{figure}[t]
    \centering
    \includegraphics[width=0.98\columnwidth]{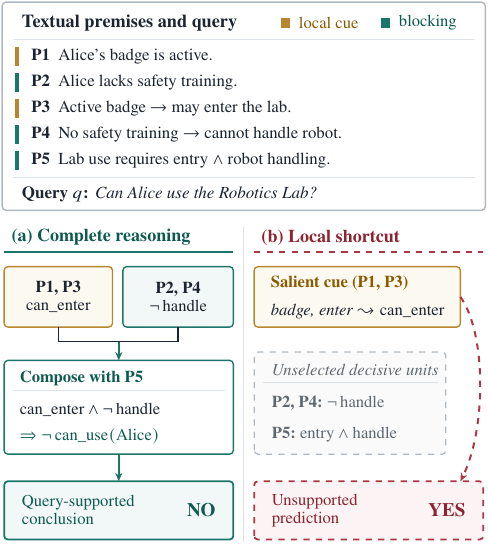}
    \caption{Complete reasoning follows the P2/P4/P5 blocking chain to \textsc{No}, whereas a local-pattern shortcut stops at the P1/P3 entry cue and predicts \textsc{Yes}.}
    \label{fig:reasoning_example}
\end{figure}
Under final-label supervision alone, learned computation often breaks when chain length or premise combinations shift \citep{lake2018generalization,keysers2020measuring}, leaving models vulnerable to \emph{reasoning shortcuts} that match locally salient cues instead of all query-required evidence \citep{jiang2019avoiding,geirhos2020shortcut,ho2022survey}.

\Cref{fig:reasoning_example} makes this failure concrete. P1 and P3 establish only that Alice's active badge permits entry to the Robotics Lab, not that she may use it. P5 additionally requires handling the robot, and P2 and P4 show that her missing safety training blocks that condition, so the complete derivation yields \textsc{No}. A shortcut stops at the local badge-entry cue and predicts an unsupported \textsc{Yes}. The challenge is to compose every query-decisive unit, including a blocking condition that overturns a locally plausible answer.

Existing approaches face a structural dilemma between input generality and intermediate control. Pretrained text encoders preserve the natural-language interface \citep{vaswani2017attention,devlin2019bert}, yet content compatibility and final-label training leave intermediate selection weakly constrained. Prompted chains externalize steps \citep{wei2022chain}, but generated rationales need not reflect the model's decision process \citep{turpin2023language}. Graph, proof, and neural-symbolic systems impose explicit operations \citep{velickovic2018graph,sanyal2022fairr,sun2024gfair}, yet require structural inputs such as graph edges or proof states that ordinary text tasks do not provide. Relational attention offers a middle route by combining question-conditioned control with dedicated relational operations \citep{hudson2018mac,altabaa2024abstractors,altabaa2025dual}, but answer-only training still leaves intermediate selection unconstrained and vulnerable to locally predictive cues. Addressing this dilemma requires retaining text grounding, injecting the reasoning goal into attention scoring, and allowing that selection distribution to be directly supervised.

The remaining question is not only whether units are related, but which unit should be attended to next for the reasoning goal. To bridge this gap without requiring graph or proof inputs, we make intermediate unit selection an explicit, trainable distribution that feeds directly into representation updates. We introduce Transition-Regularized Unit Attention (\trua{}), where lightweight task adapters ground candidate units and a shared unit-attention core separates inter-unit aggregation from query-guided step selection. Aggregation exchanges context through learned pair interactions, and selection injects the reasoning goal into the attention query to steer which unit is attended next. Whenever path or evidence annotations are available during training, they regularize this same selection distribution, and at inference the model operates on text alone.

Our contributions are threefold. First, we formulate multi-step selection over text as a goal-conditioned transition distribution over text-grounded units, regularized by ordered paths or unordered evidence sets under one objective and instantiated with a two-branch unit-attention core. Second, we decouple this shared core and objective from lightweight task adapters, covering both entity-path and proposition-evidence reasoning without structural inputs. Third, across four encoders and three benchmarks, controlled ablations show that unit grounding and transition regularization drive length transfer and selection alignment across attention cores, remain effective under sparse labels and distractors, and reveal how cores with similar answer accuracy still diverge in multi-premise retrieval. Code and reproduction scripts are available at \url{https://github.com/JavisOS/TRUA-AAAI27}.

\section{Related Work}
\label{sec:related}

\paragraph{Reasoning shortcuts.}
Shortcuts arise from annotation artifacts \citep{jia2017adversarial,gururangan2018annotation} and lexical or multi-hop cues \citep{niven2019probing,jiang2019avoiding}. Recent work tests plausible distractors \citep{bhuiya2024distractors}, filters co-occurrence cues \citep{yang2025latent}, or applies counterfactual intervention \citep{liu2026crest}. In neuro-symbolic learning, unintended concept assignments can likewise satisfy symbolic constraints \citep{marconato2023concepts,takemura2026constraint}.

\paragraph{Text-input neural methods.}
Pretrained encoders retain the natural-language interface \citep{liu2019roberta,warner2025modernbert}, and entity abstractions aid length extrapolation when entity types are given \citep{gontier2022entity}. Other neural mechanisms track intermediate states more explicitly, as Breakpoint Transformers \citep{richardson2022breakpoint} supervise proposition truth beliefs at selected context points and RECKONING \citep{chen2023reckoning} folds context knowledge into model parameters via bi-level adaptation. Prompted approaches instead externalize steps through free-form chains \citep{wei2022chain}, evidence chains \citep{wu2024mindmap}, or search \citep{wang2025stepwise}.

\paragraph{Structured and relational mechanisms.}
Structured systems operate over graphs or proofs via message passing \citep{kipf2017semi,velickovic2018graph,han2025rwg}, goal-conditioned rule search \citep{minervini2020ctp,lu2022r5,khalid2025epignn}, or neural-symbolic proving \citep{rocktaschel2017ntp,sanyal2022fairr,sun2024gfair}. Relational architectures embed such operations inside the encoder, including MAC \citep{hudson2018mac}, Edge Transformers \citep{bergen2021edge}, Abstractors/RCA \citep{altabaa2024abstractors}, and DAT \citep{altabaa2025dual}.

\paragraph{Positioning.}
\trua{} bridges these directions in three ways. Graph and proof structures never enter as model inputs, serving only as optional training targets. Instead of supervising intermediate truth beliefs or folding context into weights, \trua{} regularizes which text unit is selected next under one transition objective spanning ordered paths and unordered evidence. Finally, because passive attention weights need not track model decisions \citep{jain2019attention,wiegreffe2019attention}, \trua{} departs from token-level supervised attention \citep{mi2016supervised} and auxiliary supporting-fact heads \citep{yang2018hotpotqa} by feeding its supervised inter-unit distribution directly into state updates and readout, which we evaluate as behavioral alignment and premise recall.

\section{Methodology}
\label{sec:method}

\begin{figure*}[t]
    \centering
    \includegraphics[width=0.98\textwidth]{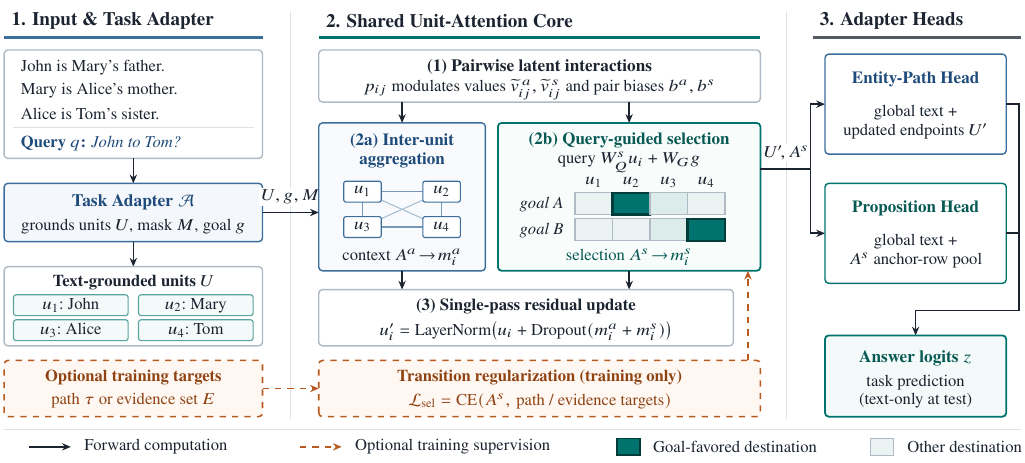}
    \caption{\trua{} maps text to grounded units via a task adapter and applies a shared two-branch unit-attention core to produce updated unit states and a goal-conditioned selection matrix. In panel~(2b), the two deep teal cells show query-guided selection from one source unit, where \textit{goal~A} favors $u_2$ and \textit{goal~B} favors $u_4$. Orange dashed arrows denote optional training-only supervision.}
    \label{fig:overview}
\end{figure*}

\paragraph{Framework and task representation.}
As shown in \Cref{fig:overview}, \trua{} comprises a task adapter $\mathcal{A}$, a shared unit-attention core, and an adapter-specific head $\mathcal{H}_{\mathcal{A}}$. Given input $x=(c,q)$ and label $y$, $\mathcal{A}$ maps $x$ to unit states $U=[u_1;\ldots;u_N]\in\mathbb{R}^{N\times d}$, a binary validity mask $M\in\{0,1\}^{N\times N}$, and a goal vector $g\in\mathbb{R}^{d}$. Each $u_i$ represents a text-grounded reasoning unit (an entity mention or candidate sentence). The mask $M$ excludes only padding and adapter-invalid pairs (retaining all valid pairs, including entity self-pairs) without encoding any story edges or proof structure. The shared core produces updated states $U'\in\mathbb{R}^{N\times d}$ and a row-normalized selection matrix $A^s=[a^s_{ij}]\in[0,1]^{N\times N}$ over valid destinations $\mathcal{V}_i=\{j:M_{ij}=1\}$, and $\mathcal{H}_{\mathcal{A}}(U',A^s,x)$ outputs answer logits $z$. \Cref{alg:trua} summarizes the forward pass and training step.

We instantiate two adapters under the same core equations (\Cref{tab:adapter_summary}; \Cref{app:adapters}). For ordered chains over identifiable entities, the \textit{entity adapter} treats grounded entities as units and uses the queried destination entity as $g$. For fact- or rule-based evidence without a canonical entity path, the \textit{proposition adapter} encodes candidate sentences as units and encodes $q$ as both $g$ and a prepended query anchor whose row in $A^s$ pools all valid sentences (excluding the anchor itself). Training annotations are derived deterministically from benchmark metadata (official story graphs in \clutrr{}, and proof or trace strings in ProofWriter and RuleTaker, including failure traces for \texttt{False} RuleTaker training examples) and are never used at inference.

\begin{algorithm}[b]
\caption{Transition-Regularized Unit Attention}
\label{alg:trua}
\begin{algorithmic}[1]
\REQUIRE Example $(x,y)$, task adapter $\mathcal{A}$, optional annotations $\xi$
\ENSURE Answer logits $z$ and selection matrix $A^s$
\STATE $(U,g,M)\leftarrow\mathcal{A}(x)$
\STATE Infer $p_{ij}$ and $\widetilde v_{ij}^a,\widetilde v_{ij}^s$ for all $(i,j)$ with $M_{ij}=1$
\STATE Compute masked $S^a,S^s(g)$; row-normalize to $A^a,A^s$
\STATE $m_i^b\leftarrow\sum_{j:M_{ij}=1}a_{ij}^b\widetilde v_{ij}^b$ for $b\in\{a,s\}$
\STATE $u_i'\leftarrow\operatorname{LayerNorm}(u_i+\operatorname{Dropout}(m_i^a+m_i^s))$
\STATE $z\leftarrow\mathcal{H}_{\mathcal A}(U',A^s,x)$
\STATE Build targets from $\xi$; compute $\mathcal{L}_{\mathrm{ans}}^{\mathcal A}$ and available $\mathcal{L}_{\mathrm{sel}},\mathcal{L}_{\mathrm{edge}}$
\STATE $\mathcal{L}\leftarrow\mathcal{L}_{\mathrm{ans}}^{\mathcal A}+\lambda_{\mathrm{sel}}\mathcal{L}_{\mathrm{sel}}+\lambda_{\mathrm{edge}}\mathcal{L}_{\mathrm{edge}}$
\STATE Update parameters with $\mathcal{L}$; \textbf{return} $z,A^s$
\end{algorithmic}
\end{algorithm}

\paragraph{Shared unit-attention core.}
We instantiate the shared core as a single layer with two parallel branches, an aggregation branch $a$ that gathers context across units and a selection branch $s$ that highlights destinations relevant to the current goal. Messages from both branches jointly update the unit states.

For each valid pair $(i,j)$ with $M_{ij}=1$, a lightweight interaction module weights $R$ learned latent interaction channels $p_{ij}$ and modulates the projected destination values:
\begin{align*}
p_{ij}&=\softmax\!\left(\MLP_{\mathrm{int}}([u_i;u_j;u_i\odot u_j])\right),\\
\widetilde v_{ij}^{b}&=(W_V^b u_j)\odot(\mathbf{1}+\Gamma^{\top}p_{ij})+B^{\top}p_{ij}, \quad b\in\{a,s\},
\end{align*}
with shared scale and shift banks $\Gamma,B\in\mathbb{R}^{R\times d}$ and branch-specific value projections $W_V^a,W_V^s$. Because $p_{ij}$ depends on both $u_i$ and $u_j$, a destination's value can vary across sources.

While $\widetilde v_{ij}^{b}$ specifies what information $u_j$ provides to $u_i$, the attention score determines its weight. Each branch combines content compatibility with learned interaction biases $b^a,b^s\in\mathbb{R}^{R}$, and branch $s$ additionally injects the projected goal $W_Gg$ into the source query:
\begin{align*}
S_{ij}^{a}&=\frac{\langle W_Q^a u_i,W_K^a u_j\rangle}{\sqrt d}+p_{ij}^{\top}b^a,\\
S_{ij}^{s}&=\frac{\langle W_Q^s u_i+W_Gg,W_K^s u_j\rangle}{\sqrt d}+p_{ij}^{\top}b^s.
\end{align*}
To see how the goal affects selection, hold unit states fixed across two goal vectors $g$ and $\bar g$:
\begin{equation*}
S_{ij}^{s}(g)-S_{ij}^{s}(\bar g)=\frac{\langle W_G(g-\bar g),W_K^s u_j\rangle}{\sqrt d}.
\end{equation*}
Because $W_K^s u_j$ varies with $j$, changing the goal differentially shifts destination scores and their normalized weights. Source and interaction terms remain in $S_{ij}^s$, so the goal guides rather than replaces content matching.

After masking invalid pairs and row-normalizing $a_{i:}^{b}=\softmax(S_{i:}^{b})$, each branch forms a message $m_i^b=\sum_j a_{ij}^b\widetilde v_{ij}^b$, and a single residual update produces \mbox{$u_i'=\operatorname{LayerNorm}(u_i+\operatorname{Dropout}(m_i^a+m_i^s))$}. This separation lets a unit supply context through branch $a$ without competing as a goal destination in branch $s$, and the core runs in one parallel pass without iterative hop stacking.

\paragraph{Transition regularization and learning.}
Training combines answer prediction with optional supervision of $A^s$. Let $\mathcal{I}$ be the set of supervised source rows and $t_{i:}$ the adapter-constructed target distribution over valid destinations $\mathcal{V}_i$. When $\mathcal{I}\neq\varnothing$,
\begin{equation*}
\mathcal{L}_{\mathrm{sel}}
=-\frac{1}{|\mathcal{I}|}\sum_{i\in\mathcal{I}}\sum_{j\in\mathcal{V}_i}t_{ij}\log a_{ij}^{s},
\end{equation*}
and $\mathcal{L}_{\mathrm{sel}}=0$ otherwise. The two adapters construct $t_{i:}$ according to their supervision structure. For an ordered path $\tau=(r_0,\ldots,r_T)$, each nonfinal path unit targets its successor by setting $\mathcal{I}=\{r_0,\ldots,r_{T-1}\}$ and $t_{r_tj}=\mathbb{I}[j=r_{t+1}]$. For an unordered evidence set $E$, only the query anchor row is supervised with a uniform distribution over $E$, with $\mathcal{I}=\{\mathrm{anc}\}$ and $t_{\mathrm{anc},j}=\mathbb{I}[j\in E]/|E|$. Thus paths preserve step order whereas evidence sets do not, yet both supervise the same matrix $A^s$, which feeds back into $u_i'$ and (for proposition tasks) into sentence pooling. Combining answer cross-entropy $\mathcal{L}_{\mathrm{ans}}^{\mathcal A}$ with optional edge-relation classification $\mathcal{L}_{\mathrm{edge}}$ on consecutive entity-path pairs gives
\begin{equation*}
\mathcal{L}=\mathcal{L}_{\mathrm{ans}}^{\mathcal A}+\lambda_{\mathrm{sel}}\mathcal{L}_{\mathrm{sel}}+\lambda_{\mathrm{edge}}\mathcal{L}_{\mathrm{edge}},
\end{equation*}
where unavailable auxiliary terms are set to zero.

\begin{table}[t]
\centering
\footnotesize
\renewcommand{\arraystretch}{1.10}
\setlength{\tabcolsep}{2.2pt}
\begin{tabular}{@{}lll@{}}
\toprule
Role & Entity adapter & Proposition adapter \\
\midrule
Unit & Entity mention & Candidate sentence \\
Goal & Destination entity & Representation of query $q$ \\
Supervised rows & Nonfinal path units & Query anchor row \\
Target & Next unit (one-hot) & Evidence set (uniform) \\
Readout & Global + endpoints & Global + $A^s$-weighted pool \\
\bottomrule
\end{tabular}
\caption{Units, goals, supervision targets, and readout for the two benchmark adapters sharing the same core equations.}
\label{tab:adapter_summary}
\end{table}

With $N$ grounded units, the dense core takes $O(Nd^2+N^2(d^2+Rd))$ time and $O(N^2(d+R)+Nd)$ activation memory, running after text is compressed into entities or sentences. Excluding the encoder and adapter heads, the shared core adds $O(d^2+Rd)$ parameters, and adapting \trua{} to a new task requires specifying only $(U,g,M)$, targets, and readout (\Cref{app:objectives,app:complexity}).

\section{Experiments}
\label{sec:experiments}

\subsection{Experimental Setup}
We evaluate entity-path reasoning on \clutrr{} \citep{sinha2019clutrr}, and proposition-evidence reasoning on three-way ProofWriter OWA \citep{tafjord2021proofwriter} and binary RuleTaker \citep{clark2020transformers}. \clutrr{} trains on official task lengths 2--3 and tests on lengths 2--10, selecting checkpoints on held-out lengths 4--10 of an independent development split. Because official task length and derived shortest-path length differ on part of the test set, we report official length as our primary grouping and verify consistency by derived path length. ProofWriter trains on depths 0--2 and tests on held-out depth-3 (D3) and depth-5 (D5) configurations. RuleTaker trains on question depth (QDep) 1--2 and evaluates through QDep 5, reporting both standard seen-depth dev selection and an independent, theory-disjoint QDep 3--5 dev selection aligned with \clutrr{}.

We pair \trua{} with BERT \citep{devlin2019bert}, RoBERTa \citep{liu2019roberta}, DeBERTa-v3 \citep{he2023debertav3}, and ModernBERT \citep{warner2025modernbert}. \emph{Vanilla FT} uses a global first-token classifier. On \clutrr{}, Vanilla FT, answer-only DAT, and \trua{} all share the same original-plus-renamed entity-view answer loss. We distinguish \emph{answer-only DAT} (a two-layer DAT core with FFN adapted to our units under answer supervision alone) from \emph{matched DAT}, which adds the same query access, readout, and intermediate supervision as \trua{}. \emph{Matched content} replaces the \trua{} core with conventional content attention under the identical adapter, query anchor, readout, and auxiliary loss. Controlled runs train for 10 epochs across seeds 0, 1, and 42, reporting three-seed means and sample standard deviations. Transition@1 and Evidence@1 measure top-1 agreement with the next path unit and reference evidence, respectively (\Cref{app:data,app:training}).

\begin{table*}[t]
\centering
\footnotesize
\renewcommand{\arraystretch}{1.04}
\setlength{\tabcolsep}{2.5pt}
\begin{tabular*}{\textwidth}{@{\extracolsep{\fill}}ll*{9}{c}@{}}
\toprule
& & \multicolumn{3}{c}{\clutrr{}} &
\multicolumn{2}{c}{ProofWriter D3} &
\multicolumn{2}{c}{ProofWriter D5} &
\multicolumn{2}{c}{RuleTaker} \\
\cmidrule(lr){3-5}\cmidrule(lr){6-7}
\cmidrule(lr){8-9}\cmidrule(l){10-11}
Backbone & Method & A & H4--10 & T@1 & A & E@1 & A & E@1 & A & E@1 \\
\midrule
BERT & Vanilla FT & $.348$ & $.266$ & -- & $.911^\dagger$ & -- & $.799^\dagger$ & -- & $.892$ & -- \\
BERT & \trua{} & $\mathbf{.390}$ & $\mathbf{.323}$ & $\mathbf{.463}$ & $\mathbf{.926}^\dagger$ & $\mathbf{.860}^\dagger$ & $\mathbf{.819}^\dagger$ & $\mathbf{.847}^\dagger$ & $\mathbf{.895}$ & $\mathbf{.884}$ \\
\midrule
RoBERTa & Vanilla FT & $.413$ & $.356$ & -- & $.944$ & -- & $.826$ & -- & $.545$ & -- \\
RoBERTa & \trua{} & $\mathbf{.584}$ & $\mathbf{.552}$ & $\mathbf{.495}$ & $\mathbf{.960}$ & $\mathbf{.867}$ & $\mathbf{.844}$ & $\mathbf{.857}$ & $\mathbf{.943}$ & $\mathbf{.896}$ \\
\midrule
DeBERTa-v3 & Vanilla FT & $.567$ & $.529$ & -- & $\mathbf{.910}$ & -- & $\mathbf{.775}$ & -- & $.800$ & -- \\
DeBERTa-v3 & \trua{} & $\mathbf{.682}$ & $\mathbf{.663}$ & $\mathbf{.498}$ & $.897$ & $\mathbf{.873}$ & $.772$ & $\mathbf{.863}$ & $\mathbf{.889}$ & $\mathbf{.880}$ \\
DeBERTa-v3 & DAT (ans.-only) & $.609$ & $.576$ & $.170$ & $.906$ & $.256$ & $.772$ & $.218$ & $.729$ & $.234$ \\
\midrule
ModernBERT & Vanilla FT & $.387$ & $.323$ & -- & $.889$ & -- & $.756$ & -- & $.884$ & -- \\
ModernBERT & \trua{} & $\mathbf{.547}$ & $\mathbf{.508}$ & $\mathbf{.513}$ & $\mathbf{.903}$ & $\mathbf{.839}$ & $\mathbf{.768}$ & $\mathbf{.829}$ & $\mathbf{.893}$ & $\mathbf{.872}$ \\
ModernBERT & DAT (ans.-only) & $.438$ & $.382$ & $.169$ & $.888$ & $.226$ & $.752$ & $.206$ & $.794$ & $.331$ \\
\bottomrule
\end{tabular*}
\caption{Controlled three-seed means across backbones and tasks (A: overall accuracy; H4--10: held-out \clutrr{} lengths 4--10; T@1: Transition@1; E@1: Evidence@1; RuleTaker uses seen-depth dev selection here). Bold marks the highest mean per backbone and metric. $^\dagger$BERT ProofWriter uses the retrained paired batch matching \cref{tab:proofwriter_query_content} (initial batch: Vanilla FT/\trua{} $.935/.932$ at D3 and $.833/.823$ at D5, within run-to-run SD; \Cref{app:full_results} reports both batches and SDs).}
\label{tab:headline_results}
\end{table*}

\subsection{Results Across Tasks and Backbones}
\Cref{tab:headline_results} shows a consistent pattern across reasoning regimes. When queries require composing unseen entity chains (\clutrr{}) or stabilizing multi-step rule deduction (RuleTaker), final-label fine-tuning leaves intermediate steps under-constrained, whereas \trua{} improves generalization across all four encoder families (confirmed on \clutrr{} by derived shortest-path length as well, $61.8\%$ vs.\ $51.6\%$ on DeBERTa-v3) and prevents the near-chance degradation seen for Vanilla FT on RoBERTa RuleTaker. On ProofWriter, where standard encoders already reach high accuracy, \trua{} matches Vanilla FT on answers and turns intermediate premise selection into an explicit, reference-aligned distribution.

Against answer-only DAT, \trua{} improves both held-out \clutrr{} and RuleTaker on DeBERTa-v3 and ModernBERT and lifts Transition@1 and Evidence@1 far above near-chance levels, showing that relational attention layers require goal-conditioned supervision to track reference steps.

\subsection{Comparison with External Reasoning Systems}
To situate single-pass text-only transition regularization among broader paradigms, \Cref{tab:external_results} compares \trua{} with counterfactual shortcut baselines, instruction-tuned LLMs, and graph or proof systems, ranking methods strictly on identical test examples and label spaces (\Cref{app:comparison}).

On \clutrr{}, under identical DeBERTa-v3 weights, training lengths, and dev selection, \trua{} outperforms counterfactual representation filtering (CREST-style; \citealt{liu2026crest}) on every seed ($+6.9$~pp on held-out lengths 4--10), indicating that supervising unit transitions extrapolates over longer horizons more reliably than output-level counterfactual penalties. Base-sized \trua{} also exceeds RAT and approaches zero-shot GPT-5.2 \citep{openai2025gpt52}. Structured-edge Edge Transformer \citep{bergen2021edge} and Gemini 3.1 Pro \citep{googledeepmind2026gemini31pro} serve as upper contextual references.

On ProofWriter OWA D3, fine-tuned encoders including RoBERTa \trua{} and Vanilla FT surpass the two-stage 13B LoGiPT-Instruct pipeline \citep{feng2024logipt}. On the in-distribution three-way GFaiR split, DeBERTa-v3 \trua{} reaches the near-ceiling regime already attained by standard encoders (RoBERTa $98.9\%$ in \citealt{sun2024gfair}) and iterative proof generators, and outputs explicit premise weights in one pass. Provers trained on deeper splits or distinct test populations \citep{sanyal2022fairr,qu2022ibr,yang2022nlproofs} are listed for context.

\begin{table*}[t]
\centering
\footnotesize
\renewcommand{\arraystretch}{1.02}
\setlength{\tabcolsep}{3.5pt}
\begin{tabularx}{\textwidth}{@{}lYcc@{}}
\toprule
Method & Setting / test population & Overall / Ans. & Long / Proof \\
\midrule
\multicolumn{4}{@{}l}{\textit{\clutrr{} (verified matched test set, 1,146 ex., 21 labels, train 2--3, identical dev selection)}} \\
CREST-style \citep{liu2026crest} & DeBERTa-v3 rerun, train 2--3 & $.638{\pm}.040$ & $.500{\pm}.058$ \\
\textbf{\trua{}} & DeBERTa-v3, train 2--3 & $\mathbf{.682}{\pm}.023$ & $\mathbf{.579}{\pm}.033$ \\
Edge Transf.\ / RAT \citep{bergen2021edge} & Context (unranked): graph / relation-aware models & $.806$ / $.551$ & $.684$ / $.347$ \\
GPT-5.2 / Gemini 3.1 Pro \citep{openai2025gpt52,googledeepmind2026gemini31pro} & Context (unranked): zero-shot API on raw text & $.698$ / $.801$ & $.639$ / $.783$ \\
\midrule
\multicolumn{4}{@{}l}{\textit{ProofWriter OWA D3 (verified matched test set, 20,346 three-way ex.)}} \\
LoGiPT \citep{feng2024logipt} & CodeLlama-13B-Instruct, two-stage, train D0--3 & $.872$ & -- \\
\textbf{\trua{}} & RoBERTa, train D0--2 & $\mathbf{.960}{\pm}.019$ & -- \\
FaiRR \citep{sanyal2022fairr} & Context (unranked): local official pipeline, train D0--3 & $.984$ & $.972$ \\
\midrule
\multicolumn{4}{@{}l}{\textit{GFaiR split (\texttt{ruletaker\_3ext\_sat}, verified matched 25,785 three-way ex.; in-distribution)}} \\
GFaiR \citep{sun2024gfair} & Local official pipeline / paper-reported & $.916$ / $.981$ & $.909$ / $.980$ \\
\textbf{\trua{}} & DeBERTa-v3, three-way & $\mathbf{.993}{\pm}.002$ & -- \\
\midrule
\multicolumn{4}{@{}l}{\textit{Additional proposition references (distinct test populations; unranked)}} \\
IBR \citep{qu2022ibr} & RuleTaker orig.\ D5 (20,181 ex.) & $.994$ & $.937$ \\
NLProofS \citep{yang2022nlproofs} & Author preds., OWA D3ext (26,370 ex.) & $.993$ & $.992$ \\
\bottomrule
\end{tabularx}
\caption{External comparisons separating verified matched test sets (bolded) from contextual references (unranked). Columns report overall (2--10) and long-chain (6--10) accuracy on \clutrr{}, and answer / proof accuracy on proposition tasks. Proof-accuracy cells show dashes for \trua{}, which outputs answers and selection weights without generating proofs (\Cref{app:comparison}).}
\label{tab:external_results}
\end{table*}

\subsection{Length Transfer, Framework Attribution, and Robustness}
\label{sec:clutrr_results}

\begin{figure}[t]
\centering
\includegraphics[width=0.98\columnwidth]{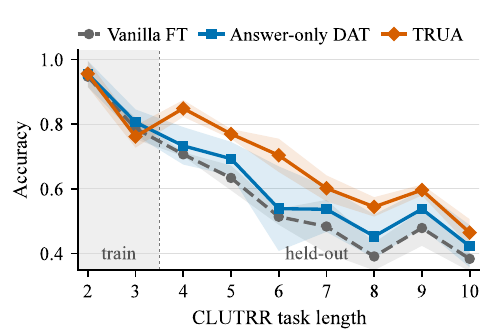}
\caption{\trua{} exceeds Vanilla FT and answer-only DAT at every held-out \clutrr{} length (4--10). DeBERTa-v3 accuracy by official task length (train 2--3, held out 4--10; shading: three-seed SD).}
\label{fig:clutrr_length_generalization}
\end{figure}

As \clutrr{} chain length grows from 4 to 10 (\Cref{fig:clutrr_length_generalization}), Vanilla FT and answer-only DAT decline overall as final-label supervision weakens over longer compositions, whereas \trua{} sustains a clear margin across the held-out horizon. To test whether this gain comes from our two-branch block or the broader unit-transition formulation, \Cref{tab:clutrr_objectives} decomposes objectives on the single-layer \trua{} core alongside a $2\times 2$ comparison with the two-layer DAT core.

In \Cref{tab:clutrr_objectives}, entity-unit grounding alone (\emph{Answer only}) lifts \trua{} above Vanilla FT on every seed, and intermediate supervision raises \emph{both} cores on all seeds to comparable held-out accuracy and roughly $50\%$ Transition@1. Because the two cores match within seed variance under identical supervision, length transfer and step alignment stem from the unit-transition framework and transfer across cores. Within \trua{}, edge classification and transition regularization yield similar entity-path accuracy, yet only transition regularization aligns step selection and extends to unordered propositions.

\begin{table}[t]
\centering
\footnotesize
\renewcommand{\arraystretch}{1.02}
\setlength{\tabcolsep}{1.8pt}
\begin{tabular}{@{}lccc@{}}
\toprule
Core / Supervision & Overall & H4--10 & T@1 \\
\midrule
\multicolumn{4}{@{}l}{\textit{\trua{} core (1-layer, 195.45M params)}} \\
Answer only & $.624{\pm}.033$ & $.599{\pm}.037$ & $.195{\pm}.009$ \\
Answer + transition & $.669{\pm}.020$ & $.647{\pm}.024$ & $.491{\pm}.026$ \\
Answer + edge & $.681{\pm}.040$ & $.661{\pm}.044$ & $.146{\pm}.026$ \\
Answer + trans. + edge & $.682{\pm}.023$ & $.663{\pm}.027$ & $.498{\pm}.007$ \\
\midrule
\multicolumn{4}{@{}l}{\textit{DAT core (2-layer w/ FFN; 198.04M / 199.82M params)}} \\
Answer only & $.609{\pm}.053$ & $.576{\pm}.064$ & $.170{\pm}.013$ \\
Answer + trans. + edge & $\mathbf{.692}{\pm}.013$ & $\mathbf{.671}{\pm}.012$ & $\mathbf{.500}{\pm}.027$ \\
\bottomrule
\end{tabular}
\caption{\clutrr{} objective decomposition and core$\times$supervision matrix (DeBERTa-v3, seeds 0/1/42; full-test T@1). Path and edge supervision lift both cores for all seeds.}
\label{tab:clutrr_objectives}
\end{table}

\paragraph{Partial supervision and official distractors.}
\Cref{tab:clutrr_robust_partial} tests label efficiency and context noise. With the entity adapter unchanged, supervising paths and edges on $10\%$ of \clutrr{} training stories stays within $1.6$~pp in held-out accuracy and $0.8$~pp in Transition@1 of full supervision, showing that sparse labels suffice once units are grounded. Evaluated zero-shot on \clutrr{}'s official distractor suites, Vanilla FT drops sharply under irrelevant or disconnected facts, whereas \trua{} and matched content keep clean-level accuracy under irrelevant facts and beat Vanilla FT on every seed across both distractor types.

\begin{table}[t]
\centering
\footnotesize
\renewcommand{\arraystretch}{1.04}
\setlength{\tabcolsep}{1.2pt}
\begin{tabular}{@{}lcccc@{}}
\toprule
\multicolumn{5}{@{}l}{\textit{(a) Official distractor sets (lengths 2--3)}} \\
Method & Clean & Supp. & Irrel. & Discon. \\
\midrule
Vanilla & $.724{\pm}.046$ & $.705{\pm}.063$ & $.657{\pm}.098$ & $.575{\pm}.011$ \\
Content & $.795{\pm}.007$ & $\mathbf{.763}{\pm}.019$ & $.809{\pm}.018$ & $.676{\pm}.027$ \\
\trua{} & $\mathbf{.806}{\pm}.028$ & $.755{\pm}.036$ & $\mathbf{.819}{\pm}.013$ & $\mathbf{.696}{\pm}.029$ \\
\midrule
\multicolumn{5}{@{}l}{\textit{(b) Partial path+edge labels (\trua{}, same rerun batch)}} \\
Label fraction & \multicolumn{2}{c}{Held-out 4--10 Acc} & \multicolumn{2}{c}{Held-out T@1} \\
\midrule
10\% (1,009) & \multicolumn{2}{c}{$.633{\pm}.017$} & \multicolumn{2}{c}{$.459{\pm}.003$} \\
30\% (3,028) & \multicolumn{2}{c}{$.642{\pm}.013$} & \multicolumn{2}{c}{$.464{\pm}.013$} \\
100\% (full) & \multicolumn{2}{c}{$.648{\pm}.027$} & \multicolumn{2}{c}{$.467{\pm}.024$} \\
\bottomrule
\end{tabular}
\caption{\clutrr{} DeBERTa-v3 distractor robustness (Vanilla: Vanilla FT; Content: matched content; 146/139/138/138 ex.\ across distinct test sets) and partial-label efficiency (three-seed mean$\pm$SD).}
\label{tab:clutrr_robust_partial}
\end{table}

\subsection{Proposition Reasoning and Complete-Support Coverage}

\begin{table}[t]
\centering
\footnotesize
\renewcommand{\arraystretch}{1.02}
\setlength{\tabcolsep}{2.4pt}
\begin{tabular}{@{}lccccc@{}}
\toprule
Core & D3 A & D3 E@1 & D5 A & D5 E@1 & CS@10$^\ddagger$ \\
\midrule
Content & $.924$ & $.936$ & $.817$ & $.922$ & $.622{\pm}.030$ \\
\trua{} & $\mathbf{.926}$ & $.860$ & $\mathbf{.819}$ & $.847$ & $.670{\pm}.009$ \\
Matched DAT & $.920$ & $\mathbf{.983}$ & $.809$ & $\mathbf{.973}$ & $\mathbf{.764}{\pm}.014$ \\
\bottomrule
\end{tabular}
\caption{Matched BERT/ProofWriter cores achieve similar accuracy yet diverge in complete-support coverage ($\lambda_{\mathrm{sel}}=1$; params: Content 116.57M, \trua{} 1-layer 118.56M, Matched DAT 2-layer w/ FFN 122.48M; SDs in \Cref{app:full_results}). $^\ddagger$CS@10 on the 8,498-example D3--5 T/F subset.}
\label{tab:proofwriter_query_content}
\end{table}

Under identical proposition adapters, readouts, and supervision ($\lambda_{\mathrm{sel}}=1$) on BERT/ProofWriter, swapping the full core across content attention, single-layer \trua{}, and two-layer matched DAT yields D3 and D5 accuracy within $1$~pp (\Cref{tab:proofwriter_query_content}).

\begin{figure}[t]
\centering
\includegraphics[width=0.98\columnwidth]{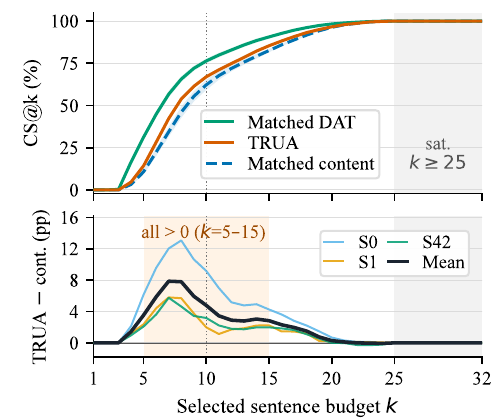}
\caption{\trua{} outperforms matched content on Complete-support@k across $k=5$--$15$ on every seed, while matched DAT reaches the highest coverage (BERT/ProofWriter depth 3--5 T/F subset, 8,498 examples). Top: three-seed mean$\pm$SD (saturated at $100\%$ for $k\ge 25$); bottom: paired \trua{} minus matched content (seeds S0/S1/S42 and mean).}
\label{fig:proofwriter_coverage}
\end{figure}

Top-1 Evidence@1 even favors content attention over \trua{}, since concentrating weight on one obvious premise scores well even when co-required rules or blockers are missed. Multi-step deduction instead requires assembling an entire supporting set. Measuring premise-set retrieval via \emph{Complete-support@k} (the fraction of deep ProofWriter examples whose top-$k$ sentences cover a complete reference proof; \Cref{tab:proofwriter_query_content,fig:proofwriter_coverage}), \trua{} recovers full premise sets more often than matched content on every seed across $k=5$--$15$, and two-layer matched DAT reaches higher coverage still. Both \trua{} and matched DAT model pairwise unit interactions beyond query-sentence similarity, which we hypothesize helps group co-required premises.

\paragraph{RuleTaker depth selection.}
Validation selection strongly shapes RuleTaker depth transfer (\Cref{app:full_results}). Selecting DeBERTa-v3 models (trained on QDep 1--2) on seen-depth validation data favors shallow decision boundaries that degrade at unseen depths, whereas an independent, theory-disjoint QDep 3--5 dev split aligned with \clutrr{} restores $88.4\%$ pooled accuracy for \trua{}, beating answer-only DAT and Vanilla FT on every seed (one Vanilla FT seed collapses to all-\texttt{True}) and staying within $0.8$~pp of matched content.

\subsection{Reference Alignment, Interventions, and Cost}
Across benchmarks, transition regularization shifts unit selection from near-uniform answer-only baselines to strong reference agreement, lifting DeBERTa-v3 alignment by $35.0$--$67.2$~pp over a uniform selector and $32.8$--$64.5$~pp over answer-only DAT (with similar gains on ModernBERT). Single-premise deletion on ProofWriter OWA, meanwhile, is largely saturated across encoders, as \trua{}, matched content, and Vanilla FT all predict \texttt{Unknown} on roughly $91\%$ of decisive deletions and pass paired edits at $\approx 89\%$ (\Cref{app:full_results}). Standard fine-tuning thus already captures local single-premise sensitivity in OWA, whereas length transfer and multi-premise retrieval are where unit-transition modeling provides clear leverage.

Operating on compressed units keeps overhead minimal. Relative to matched content attention on \clutrr{}, single-layer \trua{} adds $0.8\%$ parameters, $7.4\%$ training time, and $1.1\%$ test time ($10.75$ vs.\ $10.72$~GiB peak memory), and it uses fewer parameters than two-layer DAT at similar speed.

\section{Discussion and Limitations}
\label{sec:discussion}

Our controlled comparisons clarify how \trua{} addresses the dilemma raised in the introduction. Length transfer, distractor stability, and selection alignment stem primarily from grounding text into units and regularizing a goal-conditioned transition distribution, and these gains transfer across single-layer \trua{} and two-layer DAT cores. On entity paths, path and edge losses both aid accuracy, and transition regularization further aligns selection and extends directly to unordered evidence. When answer accuracy is close across cores, complete-support coverage still distinguishes how architectures assemble multi-premise support.

Several scope conditions point to natural extensions. \trua{} relies on task adapters for unit segmentation and metadata-derived training targets, leaving automatic unit discovery and multi-proposition sentences to future work. Our selection metrics likewise capture behavioral alignment and premise recall rather than causal reliance or formal proof validity, and extending dense $O(N^2)$ unit attention beyond controlled deductive tasks to open-domain reading via sparse pruning is a natural next step.

\section{Conclusion}
\label{sec:conclusion}

We introduced \trua{}, a framework that formulates multi-step selection over text as a goal-conditioned transition distribution over text-grounded units, regularized by ordered paths or unordered evidence sets under a single objective. Across four encoders and three benchmarks, \trua{} improves length generalization on \clutrr{} and aligns intermediate selection with reference transitions or evidence. Controlled studies show that these gains transfer across attention cores, persist under $10\%$ intermediate labeling and irrelevant distractors, and improve complete-premise retrieval on deep proofs over matched content attention. These results are consistent with reduced reliance on reasoning shortcuts and establish goal-conditioned transition regularization as a practical route toward evidence-grounded reasoning directly over text.

\section*{Acknowledgments}
This work was supported by the Zhongguancun Academy (Nos. C20250504 and XTS0006), the National Natural Science Foundation of China (No. 62606049), and the Ministry of Science and Technology of China (No. 2026ZD0127901). This work was also supported by JST CREST Grant Number JPMJCR22D3 and JSPS KAKENHI Grant Number JP25K03190.

\bibliography{trua_refs}

\clearpage
\appendix
\setcounter{secnumdepth}{1}

\section{Task Adapters and Prediction Heads}
\label{app:adapters}

The shared unit-attention core operates on unit states $U$, a binary validity mask $M$, and a goal vector $g$ in a single parallel layer without iterative hop stacking. Each task adapter specifies how raw text is grounded into candidate units, how $g$ and $M$ are constructed, which rows of $A^s$ receive optional supervision during training, and how answer logits are read out. Across all experiments, $M$ excludes only padding and adapter-invalid pairs (such as preventing the proposition query anchor from selecting itself during sentence pooling) while retaining all valid unit pairs, including entity self-pairs, without encoding story edges or proof structure. Optional supervision targets are derived deterministically from benchmark metadata during training and are never provided at inference.

\paragraph{Entity adapter.}
On \clutrr{}, the pretrained encoder jointly encodes the story and relation query. For each entity mentioned in the story, the adapter locates its first character span and averages the overlapping subword token representations to form a grounded entity unit. The query provides source- and destination-entity indices, with the destination unit serving as the goal vector $g$. The core scores all valid entity pairs, while transition supervision applies to nonfinal path-source rows. For answer prediction, the readout head sums logits from the global first-token representation and from updated endpoint features $[u'_{\mathrm{sub}};u'_{\mathrm{obj}};u'_{\mathrm{sub}}\odot u'_{\mathrm{obj}}]$. During training, one shortest valid path between the queried endpoints is extracted deterministically from official story-edge metadata so that consecutive path units define next-step transition targets and their relation labels define optional edge-classification targets.

\begin{figure*}[!t]
\centering
\includegraphics[width=0.96\textwidth]{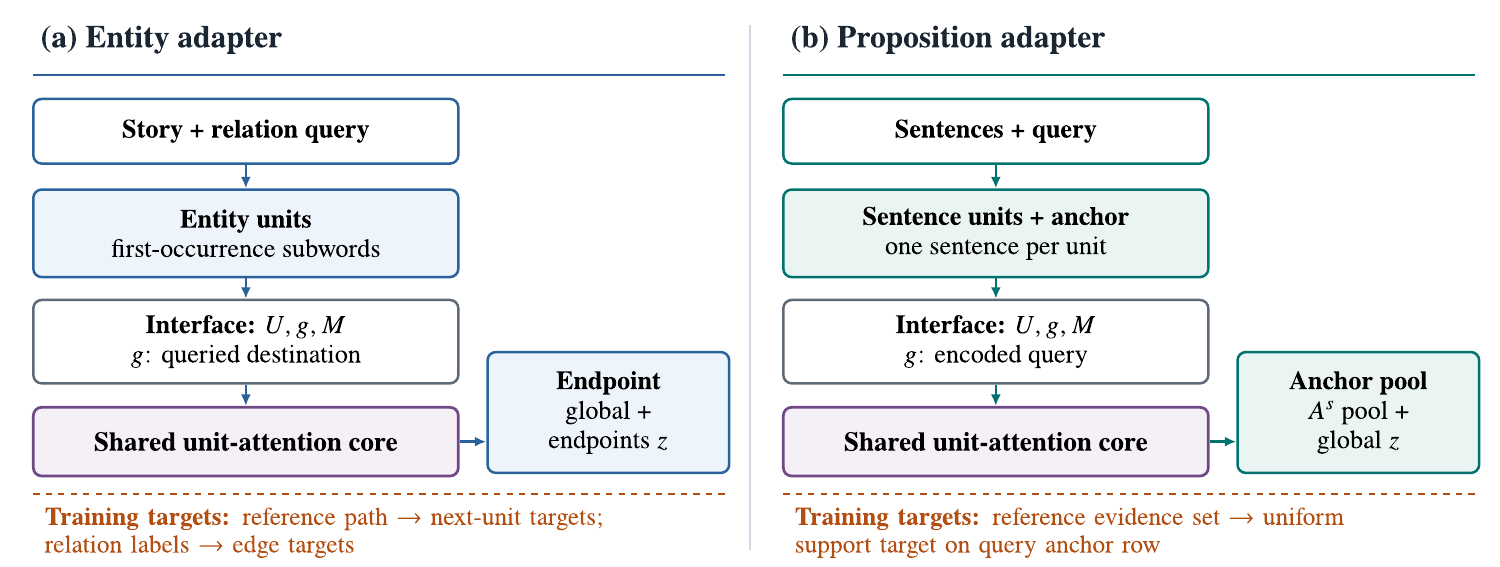}
\caption{The two benchmark-specific adapter instantiations sharing the single-layer unit-attention core. Solid arrows denote forward computation, and lower notes summarize optional metadata-derived training targets.}
\label{fig:appendix_adapters}
\end{figure*}

\paragraph{Proposition adapter.}
On ProofWriter and RuleTaker, each candidate context sentence is encoded into a proposition unit through its first-token state and a linear projection. The query is encoded separately to supply both $g$ and a prepended query anchor unit whose row in $A^s$ produces normalized selection weights over all valid candidate sentences. The readout head pools the updated sentence states using these anchor-row weights, concatenates the pooled representation with a global context-query state, and maps the combined vector through a classification MLP. During training, reference evidence sets are extracted deterministically from official proof or failure-trace strings, including 7,699 failure-trace training examples for \texttt{False} RuleTaker queries. \Cref{fig:appendix_adapters} summarizes both adapter instantiations alongside the shared core.

\section{Supervision Targets, Objectives, and Core Controls}
\label{app:objectives}

Let $A^s$ denote the masked, row-normalized selection matrix produced by the core. Given an adapter-derived reference path $\tau=(r_0,\ldots,r_T)$ on entity-path tasks, the general transition objective $\mathcal{L}_{\mathrm{sel}}$ specializes to
\begin{equation*}
    \mathcal{L}_{\mathrm{trans}}
    =-\frac{1}{T}\sum_{t=0}^{T-1}\log A^s_{r_t,r_{t+1}}.
\end{equation*}
When pairwise relation labels $\ell_0,\ldots,\ell_{T-1}$ are available along the path, an auxiliary classifier predicts each relation from $[u'_{r_t};u'_{r_{t+1}};u'_{r_t}\odot u'_{r_{t+1}}]$ under mean cross-entropy $\mathcal{L}_{\mathrm{edge}}$. To prevent entity-name memorization on \clutrr{}, all controlled models (Vanilla FT, answer-only DAT, matched content, matched DAT, and \trua{}) optimize the same original-plus-renamed entity-view answer loss,
\begin{equation*}
    \mathcal{L}_{\mathrm{ans}}^{\mathrm{ent}}
    =\tfrac{1}{2}\bigl[\CE(z,y)+\CE(\widetilde z,y)\bigr],
\end{equation*}
where $z$ and $\widetilde z$ denote logits on the original story and a consistently entity-renamed view. Combining terms yields $\mathcal{L}_{\mathrm{ent}}=\mathcal{L}_{\mathrm{ans}}^{\mathrm{ent}}+\lambda_{\mathrm{trans}}\mathcal{L}_{\mathrm{trans}}+\lambda_{\mathrm{edge}}\mathcal{L}_{\mathrm{edge}}$, with $(\lambda_{\mathrm{trans}},\lambda_{\mathrm{edge}})=(\lambda_{\mathrm{sel}},\lambda_{\mathrm{edge}})=(1,1)$ in the full configuration and auxiliary losses evaluated on the original view.

For proposition reasoning with a nonempty reference evidence set $E$, $\mathcal{L}_{\mathrm{sel}}$ specializes on the query anchor row to
\begin{equation*}
    \mathcal{L}_{\mathrm{ev}}
    =-\frac{1}{|E|}\sum_{j\in E}\log A^s_{\mathrm{anc},j},
\end{equation*}
with examples having empty $E$ contributing zero auxiliary loss. Proposition models minimize $\mathcal{L}_{\mathrm{prop}}=\CE(z,y)+\lambda_{\mathrm{ev}}\mathcal{L}_{\mathrm{ev}}$ with $\lambda_{\mathrm{ev}}=\lambda_{\mathrm{sel}}=1$.

\paragraph{Matched DAT and content controls.}
These controls replace the entire core block between the shared adapter and readout head so that single-layer \trua{}, conventional content attention, and Dual Attention Transformer (DAT; \citealt{altabaa2025dual}) are compared under matched unit grounding. Both answer-only DAT and matched DAT use a two-layer DAT core in which each layer comprises four self-attention heads, four relational-attention heads, residual connections, LayerNorm, and a $768\to 1536\to 768$ GELU FFN. To supervise or evaluate unit selection on DAT, we average the four self-attention heads and four relational-attention heads of the final layer with equal weights, apply clamped log-probabilities under $M$, and row-normalize via softmax so that $\mathcal{L}_{\mathrm{sel}}$ and Transition@1 or Evidence@1 evaluate the exact same distribution. On \clutrr{}, answer-only DAT conditions on projected endpoint features, whereas matched DAT adds the same path and edge supervision as \trua{}. On ProofWriter, matched DAT shares the identical sentence adapter, query anchor, readout pooling, and $\lambda_{\mathrm{sel}}=1$ while injecting projected query features into unit states.

\section{Computational Complexity}
\label{app:complexity}

Let $N$ denote the number of grounded units, $d$ the hidden dimension, and $R$ the number of latent interaction channels. Outside the pretrained subword encoder, unit projections take $O(Nd^2)$ time, the pairwise latent-channel MLP takes $O(N^2(d^2+dR))$, and value modulation with weighted message aggregation takes $O(N^2(Rd+d))$. Together these yield $O(Nd^2+N^2(d^2+Rd))$ time complexity, $O(N^2(d+R)+Nd)$ activation memory, and $O(d^2+Rd)$ core parameters, compared with $O(Nd^2+N^2d)$ for conventional content attention over units. Because the core runs only after a full context is compressed into $N$ entities or candidate sentences (typically $N\le 32$), the quadratic pairwise term operates on a small unit graph and adds minimal wall-clock latency relative to token-level encoding.

\section{Dataset and Split Details}
\label{app:data}

\begin{table*}[!t]
\centering
\footnotesize
\renewcommand{\arraystretch}{1.10}
\setlength{\tabcolsep}{3.5pt}
\begin{tabularx}{\textwidth}{@{}>{\raggedright\arraybackslash}p{0.16\textwidth}>{\raggedright\arraybackslash}p{0.27\textwidth}>{\raggedright\arraybackslash}p{0.24\textwidth}Y@{}}
\toprule
Dataset & Split used & Evaluation signal & Role in the paper \\
\midrule
\clutrr{} (main) & 10,094 train (L2--3), 1,045 indep.\ dev (903 at L4--10), 1,146 test (L2--10) & Accuracy by task length and Transition@1 on derived paths & Length extrapolation, core$\times$supervision 2$\times$2, partial labels \\
\clutrr{} (distractors) & Official L2--3 clean, supporting, irrelevant, disconnected (146/139/138/138 ex.) & Answer accuracy with clean-trained models & Behavioral robustness to irrelevant and disconnected facts \\
ProofWriter OWA & 209,598 train / 30,352 dev (D0--2), 20,346 D3 and 20,030 D5 test & Three-way accuracy, Evidence@1, CS@k (8,498 deep T/F ex.) & Held-out depth generalization, complete-support coverage, deletion edits \\
RuleTaker (binary) & 63,796 train (QDep 1--2), 9,091 seen-depth or indep.\ QDep 3--5 dev, 44,091 test & Binary accuracy (QDep 1--5, pooled 3--5) and Evidence@1 & Dual model-selection evaluation across question depths 1--5 \\
GFaiR split (3-way) & \texttt{ruletaker\_3ext\_sat} with 89,918 train, 13,286 dev, 25,785 test & Three-way accuracy and Evidence@1 (14,039 annotated ex.) & Matched in-distribution external comparison with GFaiR \\
\bottomrule
\end{tabularx}
\caption{Summary of datasets, splits, evaluation signals, and experimental roles across primary and diagnostic studies.}
\label{tab:dataset_details}
\end{table*}

\Cref{tab:dataset_details} summarizes all primary and diagnostic splits. On \clutrr{}, we use the official \texttt{data\_089907f8} benchmark (\texttt{gen\_train23\_test2to10}), containing 10,094 training stories at lengths 2--3 and 1,146 test stories across lengths 2--10, including 1,003 held-out examples at lengths 4--10. Checkpoints are selected on 903 held-out examples (lengths 4--10) drawn from 1,045 deduplicated stories in the independently generated \texttt{data\_db9b8f04} split, which has zero content overlap with training or test stories. Official task length and graph-derived shortest-path length coincide on every training story and differ on 433 of the 1,146 test stories. We therefore follow official task length for primary reporting and verify that grouping the 838 held-out test examples with derived path lengths 4--10 gives the same conclusion (DeBERTa-v3 \trua{} $61.77\%$ vs.\ Vanilla FT $51.59\%$). Zero-shot distractor robustness is evaluated with clean-trained models on \clutrr{}'s four official length 2--3 suites covering clean (146), supporting (139), irrelevant (138), and disconnected (138) stories, where each condition is an independently sampled test set. Partial-label experiments retain path and edge targets on random $10\%$ (1,009 stories) or $30\%$ (3,028 stories) training subsets while keeping answer labels and entity-unit grounding across all stories.

ProofWriter V2020.12.3 OWA is a three-way deduction benchmark (\texttt{False}, \texttt{True}, \texttt{Unknown}) trained on depths 0--2 (209,598 train and 30,352 dev examples) and evaluated on held-out depth-3 (20,346) and depth-5 (20,030) configurations. Complete-support@k is computed over all 8,498 \texttt{True} and \texttt{False} test examples (spanning 2,353 contexts) whose ground-truth proof depth lies in 3--5. Across this deep subset, contexts contain 4--25 candidate sentences (median 18) and require minimum supporting sets of 3--11 premises (median 5) across 11,675 reference proofs. Premise-deletion diagnostics use 2,491 logically verified edit pairs across 1,551 contexts, where each pair removes either one decisive premise (flipping the gold answer to \texttt{Unknown}) or one irrelevant premise.

RuleTaker V2020.2.5.0 is a binary benchmark in which each query carries an individual question depth (QDep), defined as the minimum number of inference steps needed to answer that specific query (distinct from dataset-level maximum depth ceilings such as ProofWriter's D3 and D5 splits). Models train on 63,796 QDep 1--2 examples and are evaluated across 44,091 QDep 1--5 test queries, including 5,575, 2,245, and 2,025 queries at QDep 3, 4, and 5 (9,845 pooled deep queries). We compare checkpoints selected on the original seen-depth dev split (9,091 QDep 1--2 queries) against checkpoints selected on an independent, theory-disjoint QDep 3--5 dev split aligned with \clutrr{}'s unseen-length selection rule. Separately, the external comparison with GFaiR uses the in-distribution three-way \texttt{ruletaker\_3ext\_sat} split (89,918 train, 13,286 dev, and 25,785 test examples with zero context overlap and 7,181/7,181/11,423 \texttt{False}/\texttt{True}/\texttt{Unknown} test labels), which is distinct from binary RuleTaker depth extrapolation.

\section{Training and Compute Details}
\label{app:training}

\begin{table*}[!t]
\centering
\footnotesize
\renewcommand{\arraystretch}{1.08}
\setlength{\tabcolsep}{4pt}
\begin{tabularx}{\textwidth}{@{}>{\raggedright\arraybackslash}p{0.23\textwidth}>{\raggedright\arraybackslash}p{0.35\textwidth}Y@{}}
\toprule
Setting & Entity-path experiments & Proposition experiments \\
\midrule
Backbones & \texttt{bert-base-uncased}, \texttt{roberta-base}, \texttt{deberta-v3-base}, \texttt{ModernBERT-base} & Same four base encoders (full fine-tuning) \\
Training views & Original + consistent entity-renamed view (all models) & Original context-query example \\
Optimizer & AdamW, $\beta=(0.9,0.999)$, $\epsilon=10^{-8}$, wd $0.01$ & AdamW, $\beta=(0.9,0.999)$, $\epsilon=10^{-8}$, wd $10^{-4}$ \\
Epochs, lr, batch & 10 epochs, constant $2\times10^{-5}$, train/eval 16/32 & 10 epochs, constant $2\times10^{-5}$, train/eval 16/16 \\
Input limits & Max 512 tokens, all grounded entities, dense pairs & Max 512 tokens, $\le 32$ sentences (96 tok/sent, 64 tok/query) \\
Channels, dropout, $\lambda$ & $R=21$, dropout $0.1$, $(\lambda_{\mathrm{trans}},\lambda_{\mathrm{edge}})=(1,1)$ & $R=8$, dropout $0.1$, $\lambda_{\mathrm{ev}}=1$ \\
Model selection & Indep.\ dev pooled Acc on L4--10 (earliest epoch tie-break) & Official or indep.\ QDep 3--5 dev Acc (E@1 tie-break) \\
Random seeds & 0, 1, 42 & 0, 1, 42 \\
\bottomrule
\end{tabularx}
\caption{Training and model-selection settings for controlled experiments.}
\label{tab:training_settings}
\end{table*}

\Cref{tab:training_settings} lists all controlled hyperparameters. Every configuration trains for 10 epochs across seeds 0, 1, and 42 (using model initialization seed $s$, data-shuffling seed $s+271{,}828$, and optimization seed $s+314{,}159$) with development-only checkpoint selection, breaking exact ties in favor of the earlier epoch. On \clutrr{}, checkpoints are ranked solely by pooled accuracy over lengths 4--10 of \texttt{data\_db9b8f04}. On ProofWriter and RuleTaker, checkpoints are ranked by development answer accuracy with Evidence@1 used only to break exact ties. Input truncation is disabled in all configurations, and every example fits within the token budget with zero truncations recorded. All runs were executed on NVIDIA A100-SXM4-80GB GPUs under Ubuntu 22.04.5 LTS, Python 3.10.12, PyTorch 2.9.1+cu128, and Transformers 4.57.4. Code, configurations, and reproduction scripts are available at \url{https://github.com/JavisOS/TRUA-AAAI27}.

\section{External-System Evaluations}
\label{app:comparison}

\begin{table*}[!t]
\centering
\footnotesize
\renewcommand{\arraystretch}{1.04}
\setlength{\tabcolsep}{3.5pt}
\begin{tabularx}{\textwidth}{@{}>{\raggedright\arraybackslash}p{0.14\textwidth}>{\raggedright\arraybackslash}p{0.21\textwidth}>{\raggedright\arraybackslash}p{0.42\textwidth}Y@{}}
\toprule
Dataset & System & Implementation, training, and test population & Recorded metrics \\
\midrule
\clutrr{} & CREST-style \citep{liu2026crest} & DeBERTa-v3 rerun, train L2--3 (orig./renamed/reversed views), same L4--10 dev rule, 1,146 test ex.\ (seeds 0/1/42) & Overall, H4--10, L6--10, per-length \\
\clutrr{} & \trua{} & DeBERTa-v3 main run, train L2--3, identical 1,146 test ex.\ and dev rule (seeds 0/1/42) & Overall, H4--10, L6--10, per-length \\
\clutrr{} & Edge Transf., RAT \citep{bergen2021edge} & Released implementations using structured story edges (context, unranked) & Overall and L6--10 accuracy \\
\clutrr{} & GPT-5.2, Gemini 3.1 Pro & Zero-shot API, temp.\ 0, raw text, 1,146 test ex.\ (800 / 918 correct, context) & Overall and L6--10 accuracy \\
ProofWriter D3 & LoGiPT \citep{feng2024logipt} & Official two-stage CodeLlama-13B-Instruct, train D0--3, all 20,346 3-way D3 ex.\ (100\% parsed) & Three-way answer accuracy \\
ProofWriter D3 & \trua{}, FaiRR \citep{sanyal2022fairr} & \trua{} RoBERTa (train D0--2, 3 seeds), FaiRR local official pipeline (train D0--3, context) & Answer (and FaiRR proof) accuracy \\
GFaiR split & GFaiR \citep{sun2024gfair}, \trua{} & Official 25,785-ex.\ 3-way \texttt{ruletaker\_3ext\_sat}, GFaiR local checkpoint + paper-reported, \trua{} DeBERTa-v3 (3 seeds) & Three-way answer (and GFaiR proof) \\
Distinct splits & IBR \citep{qu2022ibr}, NLProofS \citep{yang2022nlproofs} & Context runs on RuleTaker orig.\ D5 (20,181 ex.) and author preds.\ on OWA D3ext (26,370 ex.) & Answer and proof accuracy \\
\bottomrule
\end{tabularx}
\caption{Implementation, training scope, and test-population provenance for external comparisons in the main text.}
\label{tab:external_run_details}
\end{table*}

\begin{table*}[!t]
\centering
\footnotesize
\renewcommand{\arraystretch}{1.06}
\setlength{\tabcolsep}{2.2pt}
\begin{tabularx}{\textwidth}{@{}Yccccccccc@{}}
\toprule
Method (DeBERTa-v3, train 2--3) & $T$2 & $T$3 & $T$4 & $T$5 & $T$6 & $T$7 & $T$8 & $T$9 & $T$10 \\
\midrule
CREST-style (matched rerun) & $\mathbf{.991}{\pm}.015$ & $\mathbf{.930}{\pm}.031$ & $.786{\pm}.020$ & $.730{\pm}.051$ & $.576{\pm}.080$ & $.500{\pm}.049$ & $.438{\pm}.073$ & $.538{\pm}.063$ & $\mathbf{.473}{\pm}.043$ \\
\trua{} (main experiment) & $.956{\pm}.040$ & $.762{\pm}.034$ & $\mathbf{.849}{\pm}.026$ & $\mathbf{.770}{\pm}.015$ & $\mathbf{.704}{\pm}.051$ & $\mathbf{.602}{\pm}.040$ & $\mathbf{.544}{\pm}.030$ & $\mathbf{.597}{\pm}.017$ & $.465{\pm}.041$ \\
\bottomrule
\end{tabularx}
\caption{Per-length \clutrr{} accuracy (official task lengths $T=2$--$10$, three-seed mean$\pm$SD) comparing backbone- and protocol-matched CREST-style against main \trua{}. Both train on lengths 2--3 and select checkpoints on \texttt{data\_db9b8f04} L4--10.}
\label{tab:crest_perhop}
\end{table*}

\Cref{tab:external_run_details} documents the provenance, training splits, and evaluation populations for every external system referenced in Section~4.3. To ensure fair cross-paradigm comparisons, we rank methods only when they share identical test examples and label spaces.

\paragraph{\clutrr{} vs.\ CREST-style.}
We retrained the counterfactual representation-filtering baseline CREST-style \citep{liu2026crest} on DeBERTa-v3-base over training lengths 2--3 under the identical 1,146-example test set, 21-relation label space, and \texttt{data\_db9b8f04} L4--10 selection rule (selecting epochs 8, 10, and 9 across seeds 0, 1, and 42). \trua{} outperforms CREST-style on every seed across overall test accuracy ($+7.07$, $+2.79$, and $+3.32$~pp), held-out lengths 4--10 ($+10.67$, $+4.69$, and $+5.38$~pp), and long chains 6--10 ($+12.83$, $+4.85$, and $+5.95$~pp). As detailed per hop in \Cref{tab:crest_perhop}, CREST-style achieves higher accuracy on the seen training lengths 2--3 ($94.64\pm 2.02\%$ vs.\ $81.35\pm 3.52\%$), whereas \trua{} crosses over at length 4 and maintains a consistent lead across unseen lengths 4--9, illustrating stronger compositional transfer beyond the training horizon.

\paragraph{ProofWriter OWA D3 vs.\ LoGiPT-Instruct.}
We evaluated the official two-stage LoGiPT pipeline \citep{feng2024logipt} using CodeLlama-13B-Instruct (trained across D0--3) on all 20,346 three-way ProofWriter OWA D3 test queries. After verifying our environment by reproducing $81.5\%$ on LoGiPT's 600-example evaluation subset (matching the $81.67\%$ reported for the Instruct model), full-split evaluation yielded $17{,}735/20{,}346$ ($87.17\%$) with a $100\%$ parse rate and zero output truncations. Both \trua{} ($89.7$--$96.0\%$) and Vanilla FT ($88.9$--$94.4\%$) exceed LoGiPT-Instruct across all four base encoders despite training only on D0--2, showing that compact fine-tuned encoders remain competitive deductive solvers on closed-rule OWA benchmarks.

\paragraph{Three-way GFaiR split.}
Because pretrained checkpoints for GFaiR \citep{sun2024gfair} were not publicly released, we trained the official GFaiR pipeline locally on the 25,785-example three-way \texttt{ruletaker\_3ext\_sat} benchmark, obtaining $23{,}613/25{,}785$ ($91.58\%$) answer accuracy and $90.86\%$ full-proof accuracy, and we report these alongside the paper's published figures on the same split ($98.1\%$ answer and $98.0\%$ full-proof accuracy). Trained on the identical split with $\lambda_{\mathrm{ev}}=1$, three-seed DeBERTa-v3 \trua{} achieves $99.44\%$, $99.04\%$, and $99.29\%$ across seeds 0, 1, and 42 (mean $99.26\pm 0.20\%$, selected at epochs 10, 9, and 9), with class-wise means of $99.79\%$ on \texttt{False}, $99.91\%$ on \texttt{True}, and $98.52\%$ on \texttt{Unknown}, and $85.16\pm 1.58\%$ Evidence@1 across the 14,039 proof-annotated test queries. Standard fine-tuned encoders already approach the accuracy ceiling on this in-distribution split (for example, RoBERTa reaches $98.9\%$ in \citealt{sun2024gfair}), so this comparison confirms ceiling-level parity while providing single-pass premise selection weights.

\paragraph{Contextual references.}
Systems trained with deeper supervision or evaluated on distinct populations are reported without direct ranking. FaiRR \citep{sanyal2022fairr} is evaluated via a locally trained official checkpoint trained on D0--3 ($98.4\%$ answer and $97.2\%$ proof accuracy on the 20,346 D3 OWA split). IBR \citep{qu2022ibr} is evaluated on the 20,181-example original RuleTaker depth-5 split ($99.4\%$ answer and $93.7\%$ full-proof accuracy), and NLProofS \citep{yang2022nlproofs} reflects author-released predictions rescored on the 26,370-example ProofWriter OWA depth-3ext split with dev-only threshold calibration ($99.29\%$ answer and $99.20\%$ proof accuracy).

\section{Full Results, Diagnostics, and Interventions}
\label{app:full_results}

\begin{figure*}[!t]
\centering
\includegraphics[width=0.96\textwidth]{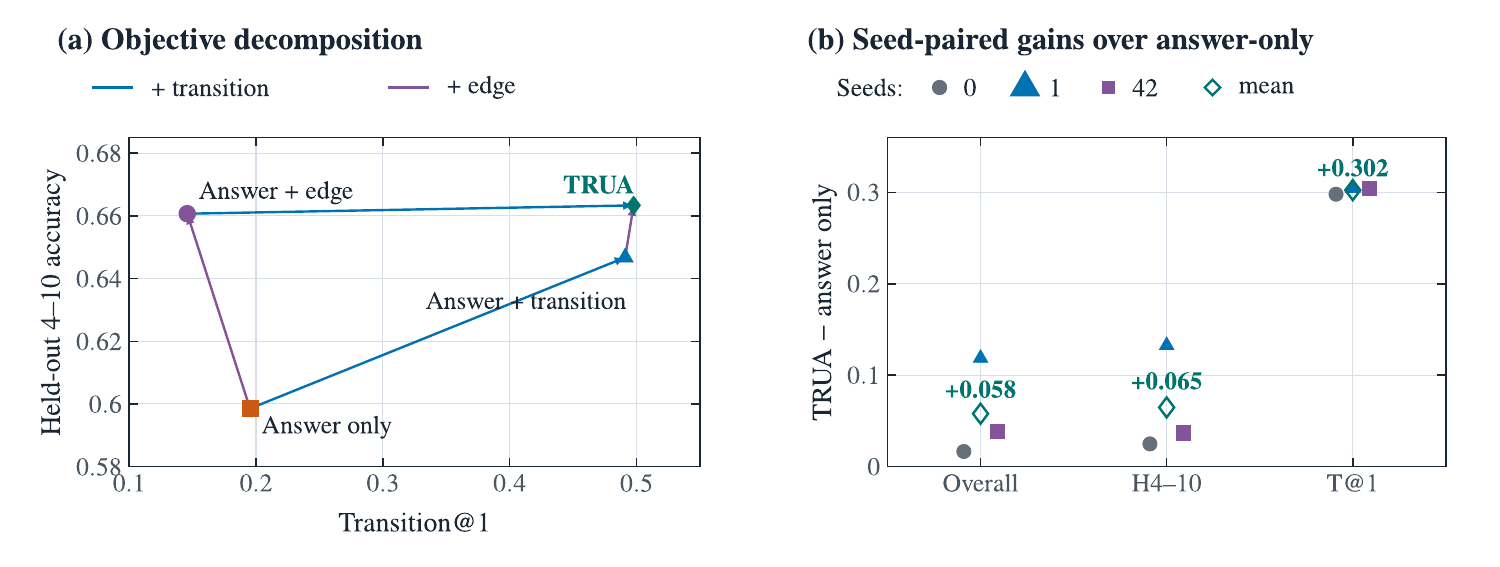}
\caption{Transition regularization specifically drives Transition@1 alignment while path and edge losses overlap on held-out \clutrr{} accuracy (DeBERTa-v3, three-seed runs). (a) Objective decomposition across held-out 4--10 accuracy and Transition@1. (b) Seed-paired gains of full \trua{} over answer-only unit attention (open diamonds denote three-seed means).}
\label{fig:clutrr_objective_diagnostics_final}
\end{figure*}

\begin{figure*}[!t]
\centering
\begin{minipage}[t]{0.32\textwidth}
\centering
\textbf{(a) \clutrr{} objectives by length}\par
\vspace{2pt}
\includegraphics[width=\linewidth]{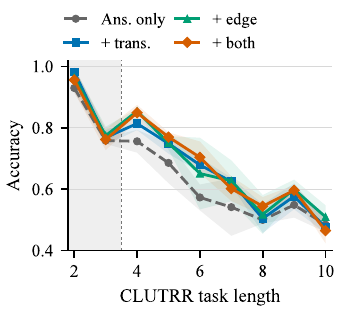}
\end{minipage}
\hfill
\begin{minipage}[t]{0.32\textwidth}
\centering
\textbf{(b) ProofWriter DeBERTa-v3}\par
\vspace{2pt}
\includegraphics[width=\linewidth]{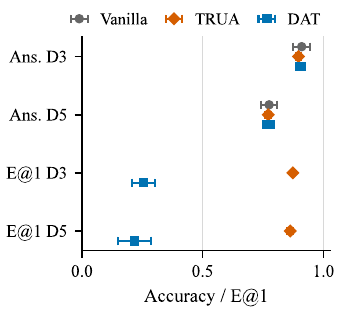}
\end{minipage}
\hfill
\begin{minipage}[t]{0.32\textwidth}
\centering
\textbf{(c) Selection vs.\ uniform}\par
\vspace{2pt}
\includegraphics[width=\linewidth]{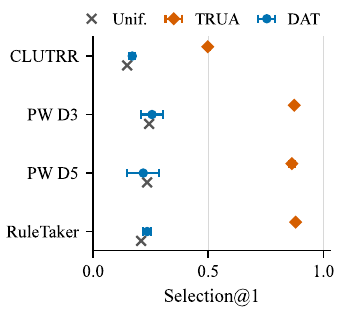}
\end{minipage}
\caption{Additional DeBERTa-v3 diagnostics (three-seed means and sample SD). (a) \clutrr{} objective variants across official task lengths. (b) ProofWriter accuracy and Evidence@1 across D3 and D5. (c) Reference-aligned selection compared with answer-only DAT and a per-example uniform selector over valid destinations.}
\label{fig:clutrr_objective_hops_and_pw}
\end{figure*}

\paragraph{Complete controlled matrices and objective diagnostics.}
\Cref{tab:clutrr_full,tab:proposition_full} expand Table~2 of the main text with three-seed sample standard deviations and matched content controls, separating the initial BERT/ProofWriter training batch from the retrained supervision-matched batch so within-batch comparisons remain exact. Two cross-table patterns reinforce our main attribution. First, in \Cref{tab:clutrr_full}, equipping conventional content attention with our entity adapter and path/edge supervision (\emph{Matched content}) lifts held-out 4--10 accuracy and Transition@1 right alongside single-layer \trua{} and two-layer Matched DAT across BERT, RoBERTa, and DeBERTa-v3, confirming that unit grounding and intermediate transition supervision drive the primary length-extrapolation gain across attention cores. Second, in \Cref{tab:proposition_full}, unanchored content attention from the initial batch leaves Evidence@1 between $.323$ and $.488$, whereas conditioning selection on the query anchor under $\lambda_{\mathrm{sel}}=1$ (\emph{Matched content}) raises Evidence@1 above $.92$ on ProofWriter, showing why goal-conditioned transition regularization is essential before comparing multi-premise coverage across cores.

\Cref{fig:clutrr_objective_diagnostics_final}, \Cref{fig:clutrr_objective_hops_and_pw}, and \Cref{tab:clutrr_perhop_full} further unpack how the auxiliary losses behave across hop lengths and tasks. In \Cref{fig:clutrr_objective_diagnostics_final}(a) and \Cref{tab:clutrr_perhop_full}, adding edge-relation supervision alone improves held-out \clutrr{} accuracy across lengths 4--10 without improving step selection ($.146$ Transition@1), whereas transition regularization simultaneously lifts held-out accuracy and drives Transition@1 to $.491$, with positive gains on every seed (\Cref{fig:clutrr_objective_diagnostics_final}b). On proposition tasks where pairwise edge labels do not exist (\Cref{fig:clutrr_objective_hops_and_pw}b,c), transition regularization raises reference selection from the near-uniform level of answer-only DAT to above $86\%$ on ProofWriter and $88\%$ on RuleTaker.

\begin{table*}[!t]
\centering
\footnotesize
\renewcommand{\arraystretch}{1.04}
\setlength{\tabcolsep}{5pt}
\begin{tabular}{@{}llccc@{}}
\toprule
Backbone & Method & Overall accuracy & Held-out 4--10 & Transition@1 \\
\midrule
BERT & Vanilla FT & $.348{\pm}.025$ & $.266{\pm}.030$ & -- \\
BERT & Matched content & $\mathbf{.403}{\pm}.019$ & $\mathbf{.343}{\pm}.021$ & $\mathbf{.481}{\pm}.010$ \\
BERT & \trua{} & $.390{\pm}.011$ & $.323{\pm}.012$ & $.463{\pm}.012$ \\
\midrule
RoBERTa & Vanilla FT & $.413{\pm}.035$ & $.356{\pm}.043$ & -- \\
RoBERTa & Matched content & $\mathbf{.586}{\pm}.020$ & $\mathbf{.555}{\pm}.026$ & $.484{\pm}.004$ \\
RoBERTa & \trua{} & $.584{\pm}.024$ & $.552{\pm}.025$ & $\mathbf{.495}{\pm}.010$ \\
\midrule
DeBERTa-v3 & Vanilla FT & $.567{\pm}.025$ & $.529{\pm}.030$ & -- \\
DeBERTa-v3 & Matched content & $.684{\pm}.036$ & $.664{\pm}.042$ & $\mathbf{.504}{\pm}.002$ \\
DeBERTa-v3 & \trua{} & $.682{\pm}.023$ & $.663{\pm}.027$ & $.498{\pm}.007$ \\
DeBERTa-v3 & DAT (ans.-only) & $.609{\pm}.053$ & $.576{\pm}.064$ & $.170{\pm}.013$ \\
DeBERTa-v3 & Matched DAT (2L) & $\mathbf{.692}{\pm}.013$ & $\mathbf{.671}{\pm}.012$ & $.500{\pm}.027$ \\
\midrule
ModernBERT & Vanilla FT & $.387{\pm}.071$ & $.323{\pm}.082$ & -- \\
ModernBERT & \trua{} & $\mathbf{.547}{\pm}.022$ & $\mathbf{.508}{\pm}.025$ & $\mathbf{.513}{\pm}.013$ \\
ModernBERT & DAT (ans.-only) & $.438{\pm}.018$ & $.382{\pm}.021$ & $.169{\pm}.022$ \\
\bottomrule
\end{tabular}
\caption{Complete \clutrr{} controlled matrix (three-seed mean$\pm$sample SD). Held-out 4--10 is the micro-average over lengths 4--10 (1,003 examples), and Transition@1 is evaluated across all 1,146 test examples.}
\label{tab:clutrr_full}
\end{table*}

\begin{table*}[!t]
\centering
\footnotesize
\renewcommand{\arraystretch}{1.05}
\setlength{\tabcolsep}{2.5pt}
\begin{tabular}{@{}llccc@{}}
\toprule
Backbone / Batch & Method & ProofWriter D3 & ProofWriter D5 & RuleTaker (seen-depth dev) \\
\midrule
BERT (retrained paired) & Vanilla FT & $.911{\pm}.009$ / -- & $.799{\pm}.017$ / -- & -- \\
BERT (retrained paired) & Matched content & $.924{\pm}.022$ / $.936{\pm}.018$ & $.817{\pm}.035$ / $.922{\pm}.017$ & -- \\
BERT (retrained paired) & \trua{} & $\mathbf{.926}{\pm}.022$ / $.860{\pm}.009$ & $\mathbf{.819}{\pm}.038$ / $.847{\pm}.008$ & -- \\
BERT (retrained paired) & Matched DAT (2L, $\lambda_{\mathrm{sel}}=1$) & $.920{\pm}.013$ / $\mathbf{.983}{\pm}.003$ & $.809{\pm}.020$ / $\mathbf{.973}{\pm}.004$ & -- \\
\midrule
BERT (initial batch) & Vanilla FT & $\mathbf{.935}{\pm}.019$ / -- & $\mathbf{.833}{\pm}.033$ / -- & $.892{\pm}.017$ / -- \\
BERT (initial batch) & Content (unanchored) & $.919{\pm}.007$ / $.423{\pm}.004$ & $.808{\pm}.012$ / $.352{\pm}.015$ & $\mathbf{.901}{\pm}.010$ / $.488{\pm}.005$ \\
BERT (initial batch) & \trua{} & $.932{\pm}.023$ / $\mathbf{.858}{\pm}.006$ & $.823{\pm}.032$ / $\mathbf{.849}{\pm}.008$ & $.895{\pm}.014$ / $\mathbf{.884}{\pm}.002$ \\
\midrule
RoBERTa & Vanilla FT & $.944{\pm}.010$ / -- & $.826{\pm}.005$ / -- & $.545{\pm}.038$ / -- \\
RoBERTa & Content (unanchored) & $.935{\pm}.014$ / $.415{\pm}.006$ & $.809{\pm}.006$ / $.323{\pm}.020$ & $.765{\pm}.139$ / $.486{\pm}.005$ \\
RoBERTa & \trua{} & $\mathbf{.960}{\pm}.019$ / $\mathbf{.867}{\pm}.004$ & $\mathbf{.844}{\pm}.029$ / $\mathbf{.857}{\pm}.010$ & $\mathbf{.943}{\pm}.021$ / $\mathbf{.896}{\pm}.005$ \\
\midrule
DeBERTa-v3 & Vanilla FT & $\mathbf{.910}{\pm}.035$ / -- & $\mathbf{.775}{\pm}.033$ / -- & $.800{\pm}.241$ / -- \\
DeBERTa-v3 & \trua{} & $.897{\pm}.010$ / $\mathbf{.873}{\pm}.006$ & $.772{\pm}.012$ / $\mathbf{.863}{\pm}.012$ & $\mathbf{.889}{\pm}.028$ / $\mathbf{.880}{\pm}.007$ \\
DeBERTa-v3 & DAT (ans.-only) & $.906{\pm}.019$ / $.256{\pm}.047$ & $.772{\pm}.021$ / $.218{\pm}.070$ & $.729{\pm}.162$ / $.234{\pm}.017$ \\
\midrule
ModernBERT & Vanilla FT & $.889{\pm}.022$ / -- & $.756{\pm}.020$ / -- & $.884{\pm}.014$ / -- \\
ModernBERT & \trua{} & $\mathbf{.903}{\pm}.029$ / $\mathbf{.839}{\pm}.003$ & $\mathbf{.768}{\pm}.017$ / $\mathbf{.829}{\pm}.006$ & $\mathbf{.893}{\pm}.006$ / $\mathbf{.872}{\pm}.015$ \\
ModernBERT & DAT (ans.-only) & $.888{\pm}.020$ / $.226{\pm}.064$ & $.752{\pm}.020$ / $.206{\pm}.116$ & $.794{\pm}.120$ / $.331{\pm}.125$ \\
\bottomrule
\end{tabular}
\caption{Complete proposition matrix (answer accuracy / Evidence@1, three-seed mean$\pm$sample SD). Both BERT/ProofWriter training batches are listed separately to preserve strict within-batch comparability.}
\label{tab:proposition_full}
\end{table*}

\begin{table*}[!t]
\centering
\footnotesize
\renewcommand{\arraystretch}{1.06}
\setlength{\tabcolsep}{2.2pt}
\begin{tabularx}{\textwidth}{@{}Yccccccccc@{}}
\toprule
Objective (\trua{} core) & $T$2 & $T$3 & $T$4 & $T$5 & $T$6 & $T$7 & $T$8 & $T$9 & $T$10 \\
\midrule
Answer only & $.930{\pm}.015$ & $.759{\pm}.011$ & $.756{\pm}.037$ & $.686{\pm}.066$ & $.573{\pm}.042$ & $.542{\pm}.093$ & $.500{\pm}.012$ & $.549{\pm}.041$ & $.485{\pm}.024$ \\
Answer + transition & $\mathbf{.982}{\pm}.015$ & $.768{\pm}.024$ & $.814{\pm}.021$ & $.749{\pm}.033$ & $.679{\pm}.024$ & $.625{\pm}.012$ & $.504{\pm}.047$ & $.577{\pm}.042$ & $.476{\pm}.019$ \\
Answer + edge & $.965{\pm}.030$ & $\mathbf{.775}{\pm}.029$ & $\mathbf{.854}{\pm}.008$ & $.751{\pm}.022$ & $.651{\pm}.117$ & $\mathbf{.627}{\pm}.067$ & $.518{\pm}.063$ & $\mathbf{.599}{\pm}.032$ & $\mathbf{.510}{\pm}.038$ \\
Answer + trans.\ + edge & $.956{\pm}.040$ & $.762{\pm}.034$ & $.849{\pm}.026$ & $\mathbf{.770}{\pm}.015$ & $\mathbf{.704}{\pm}.051$ & $.602{\pm}.040$ & $\mathbf{.544}{\pm}.030$ & $.597{\pm}.017$ & $.465{\pm}.041$ \\
\bottomrule
\end{tabularx}
\caption{Validation-selected \clutrr{} accuracy by official task length $T$ for the objective decomposition (DeBERTa-v3, three-seed mean$\pm$SD).}
\label{tab:clutrr_perhop_full}
\end{table*}

\begin{figure*}[!t]
\centering
\includegraphics[width=0.96\textwidth]{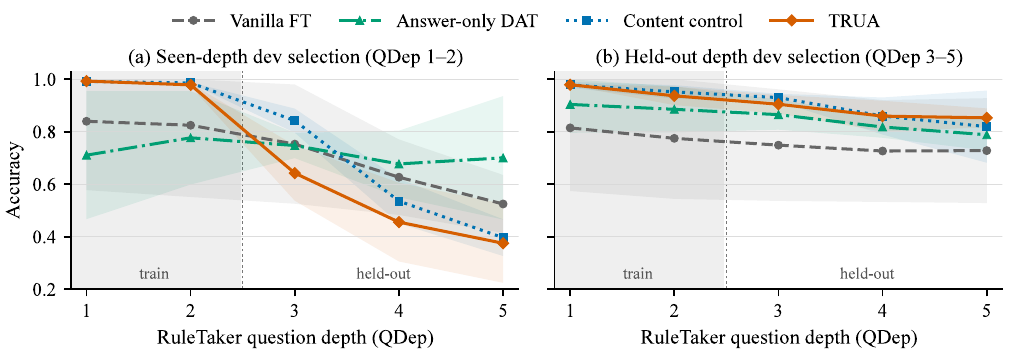}
\caption{Independent held-out depth selection lifts \trua{} and matched content sharply on RuleTaker QDep 3--5 while exposing seed instability in Vanilla FT (DeBERTa-v3, trained on QDep 1--2, shading shows three-seed sample SD). (a) Seen-depth dev selection on QDep 1--2 with an unanchored content control. (b) Independent theory-disjoint QDep 3--5 dev selection with a query-anchored matched content control (Vanilla FT seed~1 collapses to predicting all-\texttt{True}).}
\label{fig:ruletaker_dual_curve}
\end{figure*}

\begin{table*}[!t]
\centering
\footnotesize
\renewcommand{\arraystretch}{1.05}
\setlength{\tabcolsep}{3.0pt}
\begin{tabular*}{\textwidth}{@{\extracolsep{\fill}}llcccccc@{}}
\toprule
Selection protocol & Method (DeBERTa-v3) & QDep 1 & QDep 2 & QDep 3 & QDep 4 & QDep 5 & Pooled 3--5 / All \\
\midrule
Seen-depth dev & Vanilla FT & $.840{\pm}.262$ & $.825{\pm}.273$ & $.753{\pm}.227$ & $.627{\pm}.144$ & $.525{\pm}.110$ & $.677{\pm}.173$ / $.800$ \\
(QDep 1--2) & DAT (ans.-only) & $.711{\pm}.244$ & $.777{\pm}.178$ & $.748{\pm}.048$ & $.677{\pm}.127$ & $.701{\pm}.235$ & $.722{\pm}.050$ / $.729$ \\
 & Content (unanchored) & $.992{\pm}.003$ & $.986{\pm}.002$ & $.842{\pm}.046$ & $.536{\pm}.085$ & $.396{\pm}.070$ & $.681{\pm}.059$ / $.921$ \\
 & \trua{} & $.993{\pm}.001$ & $.979{\pm}.006$ & $.642{\pm}.105$ & $.456{\pm}.150$ & $.375{\pm}.151$ & $.545{\pm}.123$ / $.889$ \\
\midrule
Indep.\ deep dev & Vanilla FT$^*$ & $.815{\pm}.241$ & $.775{\pm}.231$ & $.749{\pm}.213$ & $.727{\pm}.194$ & $.728{\pm}.200$ & $.740{\pm}.205$ / $.788$ \\
(QDep 3--5) & DAT (ans.-only) & $.904{\pm}.108$ & $.886{\pm}.088$ & $.865{\pm}.057$ & $.818{\pm}.041$ & $.789{\pm}.060$ & $.839{\pm}.040$ / $.885$ \\
 & Matched content & $.979{\pm}.011$ & $.952{\pm}.026$ & $.930{\pm}.015$ & $.860{\pm}.071$ & $.819{\pm}.138$ & $\mathbf{.891}{\pm}.038$ / $.953$ \\
 & \trua{} & $.979{\pm}.003$ & $.937{\pm}.035$ & $.905{\pm}.035$ & $.860{\pm}.059$ & $.853{\pm}.036$ & $.884{\pm}.039$ / $.948$ \\
\bottomrule
\end{tabular*}
\caption{RuleTaker DeBERTa-v3 per-depth accuracy under both model-selection protocols (three-seed mean$\pm$SD across 5,575, 2,245, and 2,025 queries at QDep 3, 4, and 5, 9,845 pooled deep queries, and 44,091 total queries). $^*$Under QDep 3--5 selection, Vanilla FT seed~1 predicts \texttt{True} on all test queries and is retained in the mean and SD, while \trua{} exceeds both Vanilla FT and answer-only DAT on pooled QDep 3--5 for every seed.}
\label{tab:ruletaker_dual_protocol}
\end{table*}

\paragraph{RuleTaker dual model-selection protocols.}
\Cref{fig:ruletaker_dual_curve} and \Cref{tab:ruletaker_dual_protocol} compare DeBERTa-v3 RuleTaker depth extrapolation across QDep 1--5 under both validation-selection rules while keeping training fixed to QDep 1--2. When checkpoints are chosen solely on seen-depth QDep 1--2 validation accuracy, models approach $99\%$ on QDep 1--2 by latching onto shallow decision boundaries that degrade sharply at QDep 3--5 ($64.2\%$, $45.6\%$, and $37.5\%$ for \trua{}). Selecting every method instead on the independent, theory-disjoint QDep 3--5 development split raises \trua{} to $88.39\pm 3.93\%$ pooled across the 9,845 unseen-depth queries. Under this protocol, \trua{} surpasses answer-only DAT ($83.87\pm 4.04\%$, with seed-paired gains of $+3.92$, $+4.45$, and $+5.19$~pp) and Vanilla FT ($73.95\pm 20.48\%$, where seed~1 collapses to predicting all-\texttt{True}, with paired gains of $+6.28$, $+33.61$, and $+3.41$~pp) on every seed, and performs on par with query-anchored matched content ($89.13\pm 3.78\%$, paired differences of $-0.60$, $-0.90$, and $-0.74$~pp).

\begin{table*}[!t]
\centering
\footnotesize
\renewcommand{\arraystretch}{1.05}
\setlength{\tabcolsep}{3.5pt}
\begin{tabular*}{\textwidth}{@{\extracolsep{\fill}}lccccc@{}}
\toprule
Paired comparison (common-correct) & Seed counts ($0/1/42$) & Model~1 & Model~2 & Diff.\ (pp) & 95\% CI (pp) \\
\midrule
\trua{} vs.\ Matched content & 1,734 / 1,699 / 1,953 & $88.52{\pm}0.44\%$ & $88.37{\pm}0.73\%$ & $+0.15{\pm}0.44$ & $[-0.55,\,+0.86]$ \\
\trua{} vs.\ Vanilla FT & 1,733 / 1,650 / 1,807 & $89.72\%$ & $90.10\%$ & $-0.37$ & $[-1.05,\,+0.28]$ \\
\bottomrule
\end{tabular*}
\caption{BERT/ProofWriter premise-deletion intervention across 2,491 verified edit pairs (1,551 contexts). Columns report the percentage of pairs where both decisive- and irrelevant-premise deletions are answered correctly on each pair's common original-correct subset (row~1 reports three-seed mean$\pm$SD across paired checkpoints, row~2 reports the pooled three-seed rate, and 95\% CIs use context-cluster bootstrap conditional on fixed checkpoints). Under decisive deletion, \trua{} and Vanilla FT predict \texttt{Unknown} on $90.99\%$ and $91.72\%$ of edits, respectively.}
\label{tab:deletion_intervention}
\end{table*}

\paragraph{Premise-deletion intervention diagnostic.}
\Cref{tab:deletion_intervention} evaluates BERT/ProofWriter models on 2,491 logically verified premise-deletion pairs across 1,551 contexts. Each pair tests whether a model flips its prediction to \texttt{Unknown} when a decisive premise is removed while preserving its original prediction when an irrelevant premise is removed. On shared original-correct subsets, \trua{}, matched content, and Vanilla FT all switch to \texttt{Unknown} on roughly $91\%$ of decisive deletions and pass both edits simultaneously on roughly $89$--$90\%$ of pairs, with confidence intervals spanning zero difference. Standard OWA fine-tuning therefore already captures local sensitivity to a single missing premise, whereas compositional length extrapolation and complete multi-premise retrieval remain the regimes where explicit unit-transition modeling provides clear leverage.

\begin{table*}[!t]
\centering
\footnotesize
\renewcommand{\arraystretch}{1.05}
\setlength{\tabcolsep}{4pt}
\begin{tabular*}{\textwidth}{@{\extracolsep{\fill}}llcccc@{}}
\toprule
Depth & Method (DeBERTa-v3) & False & True & Unknown & Macro \\
\midrule
D3 & Vanilla FT & $.834{\pm}.070$ & $.845{\pm}.057$ & $.998{\pm}.000$ & $.892{\pm}.042$ \\
D3 & \trua{} & $.815{\pm}.023$ & $.819{\pm}.017$ & $.996{\pm}.002$ & $.877{\pm}.012$ \\
D3 & DAT (ans.-only) & $.828{\pm}.042$ & $.839{\pm}.027$ & $.995{\pm}.002$ & $.887{\pm}.023$ \\
\midrule
D5 & Vanilla FT & $.600{\pm}.066$ & $.613{\pm}.051$ & $.997{\pm}.000$ & $.737{\pm}.039$ \\
D5 & \trua{} & $.597{\pm}.026$ & $.605{\pm}.022$ & $.996{\pm}.002$ & $.733{\pm}.014$ \\
D5 & DAT (ans.-only) & $.593{\pm}.045$ & $.617{\pm}.036$ & $.993{\pm}.003$ & $.734{\pm}.025$ \\
\bottomrule
\end{tabular*}
\caption{Class-wise ProofWriter DeBERTa-v3 answer accuracy (three-seed mean$\pm$SD, where Macro is the unweighted mean across the three classes).}
\label{tab:proofwriter_classes}
\end{table*}

\begin{table*}[!t]
\centering
\footnotesize
\renewcommand{\arraystretch}{1.05}
\setlength{\tabcolsep}{4pt}
\begin{tabular*}{\textwidth}{@{\extracolsep{\fill}}llrrrrr@{}}
\toprule
Task (Backbone) & Method & Params.\ (M) & Train (h) & Test (s) & Train ex./s & Peak GiB \\
\midrule
\clutrr{} (DeBERTa-v3) & Vanilla FT & 183.85 & 0.30 & 6.2 & 93.4 & 10.58 \\
\clutrr{} (DeBERTa-v3) & Matched content & 193.92 & 0.34 & 6.5 & 83.6 & 10.72 \\
\clutrr{} (DeBERTa-v3) & \trua{} (1-layer core) & 195.45 & 0.36 & 6.6 & 77.8 & 10.75 \\
\clutrr{} (DeBERTa-v3) & DAT (2L, ans.-only) & 198.04 & 0.32 & 6.7 & 88.4 & 10.83 \\
\clutrr{} (DeBERTa-v3) & Matched DAT (2L) & 199.82 & -- & -- & -- & -- \\
\midrule
ProofWriter (BERT) & Vanilla FT & 110.08 & 5.17 & 136.8 & 112.7 & 4.18 \\
ProofWriter (BERT) & Matched content & 116.57 & 12.24 & 310.0 & 47.6 & 8.61 \\
ProofWriter (BERT) & \trua{} (1-layer core) & 118.56 & 12.38 & 308.0 & 47.0 & 9.02 \\
ProofWriter (BERT) & Matched DAT (2L, $\lambda_{\mathrm{sel}}=1$) & 122.48 & 12.52 & 325.2 & 46.5 & 8.76 \\
\midrule
ProofWriter (DeBERTa-v3) & Vanilla FT & 184.42 & 6.92 & 158.4 & 84.1 & 9.70 \\
ProofWriter (DeBERTa-v3) & \trua{} (1-layer core) & 192.91 & 19.90 & 477.1 & 29.3 & 29.51 \\
ProofWriter (DeBERTa-v3) & DAT (2L, ans.-only) & 196.83 & 19.99 & 476.8 & 29.1 & 29.23 \\
\midrule
RuleTaker (DeBERTa-v3) & Vanilla FT & 184.42 & 2.16 & 172.5 & 82.2 & 9.62 \\
RuleTaker (DeBERTa-v3) & \trua{} (1-layer core) & 192.91 & 6.20 & 506.5 & 28.6 & 30.16 \\
RuleTaker (DeBERTa-v3) & DAT (2L, ans.-only) & 196.83 & 6.23 & 509.9 & 28.4 & 29.88 \\
\bottomrule
\end{tabular*}
\caption{Measured parameter counts and runtime (DeBERTa-v3 rows averaged across seeds 0, 1, and 42, BERT ProofWriter rows measured on seed~0 of the matched rerun batch, and \clutrr{} Matched DAT adding 1.79M parameters for the auxiliary edge head).}
\label{tab:resources}
\end{table*}

\paragraph{Class-wise ProofWriter breakdown and computational cost.}
\Cref{tab:proofwriter_classes} reports DeBERTa-v3 ProofWriter accuracy across individual answer classes at D3 and D5. Vanilla FT, \trua{}, and answer-only DAT all exceed $99.3\%$ on \texttt{Unknown} and track closely across \texttt{True} and \texttt{False} while exhibiting lower seed variance under \trua{}, confirming balanced three-way behavior without majority-class collapse. Finally, \Cref{tab:resources} summarizes parameter counts, wall-clock training and inference times, throughput, and peak GPU memory across all benchmarks and cores. Relative to matched content attention, the single-layer \trua{} core introduces negligible runtime or memory overhead while remaining more compact than two-layer DAT.

\raggedbottom

\end{document}